\documentclass[10pt,twocolumn,letterpaper]{article}

\usepackage{cvpr}
\newcommand{\thename}{DriveEL}
\newcommand{\tablestyle}[2]{\setlength{\tabcolsep}{#1}\renewcommand{\arraystretch}{#2}\centering}

\usepackage{pifont}
\usepackage{multirow}
\usepackage[table]{xcolor}
\usepackage{makecell}
\usepackage{marvosym}
\usepackage[most]{tcolorbox}

\newtcolorbox{promptbox}[1]{
    enhanced,
    breakable,
    colback=gray!3,
    colframe=gray!35,
    boxrule=0.5pt,
    arc=1mm,
    left=7pt,
    right=7pt,
    top=6pt,
    bottom=6pt,
    title={#1},
    colbacktitle=gray!12,
    coltitle=black,
    fonttitle=\bfseries\small,
    before skip=8pt,
    after skip=8pt
}

\renewcommand{\paragraph}[1]{\vspace{.1em}\noindent\textbf{#1.}}

\definecolor{horizonblue}{RGB}{0,102,204}
\usepackage[pagebackref,breaklinks,colorlinks,allcolors=horizonblue]{hyperref}

\def\confName{CVPR}
\def\confYear{2026}

\title{
    \vspace{-4em}
    \noindent\makebox[\textwidth][s]{%
        \includegraphics[height=2em]{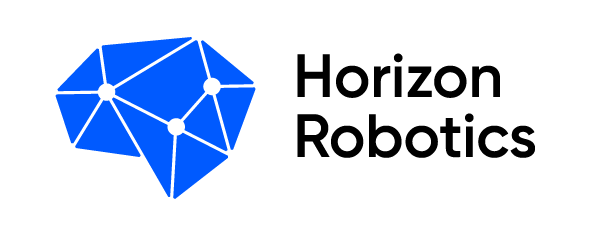}%
        \hspace{0.5em}%
        \raisebox{0.3em}{\color{gray!50}\rule{0.5pt}{1.2em}}%
        \hspace{0.5em}%
        \includegraphics[height=2em]{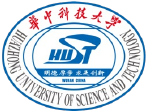}%
        \hfill
    }\\
    \vspace{0.4em}
    {\color{horizonblue}\hrule height 1pt}
    \vspace{0.8em}
    DriveEL: Learning to Drive from Experience
    \vspace{0.8em}\\
    {\color{horizonblue}\hrule height 1pt}
    \vspace{-0.5em}
}

\author{
\textbf{Yuehao Song}$^{1}$ \quad
\textbf{Yueting Zhu}$^{1}$ \quad
\textbf{Kaicheng Zhang}$^{3}$ \quad
\textbf{Shaoyu Chen}$^{2}$ \\
\textbf{Hao Gao}$^{1}$ \quad
\textbf{Hui Sun}$^{2}$ \quad
\textbf{Qian Zhang}$^{2}$ \quad
\textbf{Xinggang Wang}$^{1,\textrm{\Letter}}$ \\[0.4em]
\textsuperscript{1}\,Huazhong University of Science \& Technology \quad
\textsuperscript{2}\,Horizon Robotics \quad
\textsuperscript{3}\,Anyverse Dynamics \\[-0.4em]
}

\begin{document}
\maketitle

\renewcommand{\thefootnote}{\relax}
\footnotetext[1]{$^\textrm{\Letter}$ Corresponding author.}
\renewcommand{\thefootnote}{\arabic{footnote}}

\begin{abstract}
Autonomous driving is commonly optimized with human-provided supervision, from expert demonstrations in behavior cloning to manually designed rewards in reinforcement learning.
Experience learning offers a new paradigm in which agents extract reusable knowledge from their own behaviors and outcomes to improve their policies.
Motivated by this paradigm, we introduce \thename{}, the first experience learning framework for autonomous driving.
\thename{} extracts reusable driving principles from on-policy trajectories through an LLM-based experience extraction pipeline that analyzes driving scenes, behaviors, and evaluation feedback.
To effectively leverage these experiences, we propose a two-stage training strategy that establishes experience utilization and progressively internalizes its advantages.
In Stage 1, we use experience-guided SFT to establish the policy's ability to leverage extracted experiences for improved planning.
In Stage 2, experience internalization employs on-policy context distillation to transfer the experience-guided advantage to the experience-free policy through distributional supervision on student-generated trajectories.
We iteratively alternate experience-guided SFT and experience internalization within Stage 2 to establish and internalize new experience advantages.
This iterative process enables progressive policy improvement through repeated experience utilization and internalization.
Extensive experiments on Senna-2, NAVSIM v2, and HUGSIM demonstrate superior planning performance across diverse evaluation settings.
\end{abstract}

\section{Introduction}
\label{sec:intro}

\begin{figure}[t]
    \centering
    \includegraphics[width=0.98\linewidth]{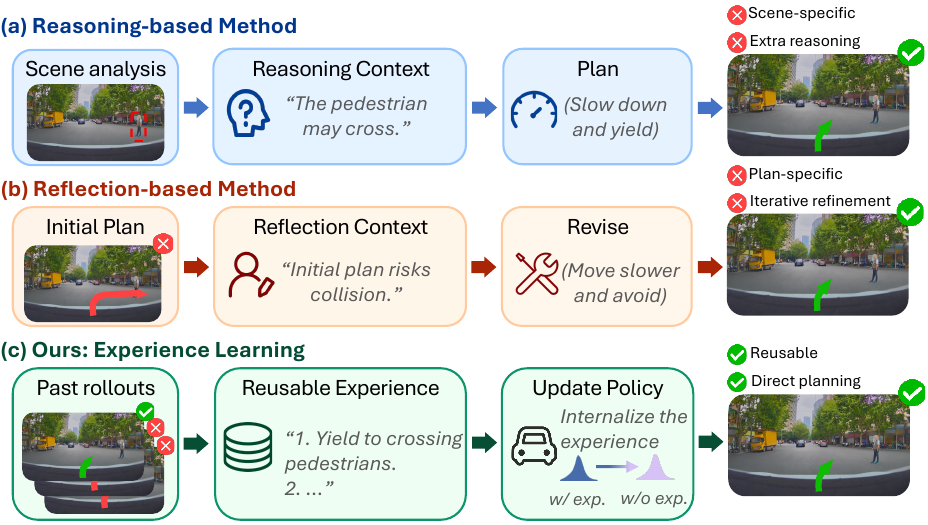}
    \caption{\textbf{Comparison of experience learning with existing driving paradigms.} (a) Reasoning-based methods plan through inference-time reasoning. (b) Reflection-based methods revise initial decisions based on feedback. (c) \thename{} extracts and internalizes reusable driving experience during training, enabling direct planning without additional CoTs at inference time.}
    \label{fig:teaser}
    \vspace{-1pt}
\end{figure}

Human drivers continuously improve by turning their own driving experiences into knowledge that guides future decisions.
In contrast, existing driving agents~\cite{uniad,vad,senna,unidrivevla} largely rely on predefined learning signals.
Behavior cloning~\cite{ChauffeurNet,transfuser} learns a driving policy by imitating expert trajectories, while reinforcement learning~\cite{rad,rad2,diffusiondrivev2,recogdrive} improves the policy by optimizing predefined rewards.
Although these paradigms provide demonstrations and evaluation signals, respectively, they do not explicitly explain how an agent interacts with the surrounding driving situation to produce a particular outcome.
Consequently, the behavioral knowledge embedded in individual driving experiences is not explicitly extracted and reused to guide future decisions.

Experience learning~\cite{ExperienceLearning} offers a way to address this limitation by transforming a driving agent's own interactions and outcomes into reusable knowledge.
Under this paradigm, encountered situations, executed actions, and their outcomes are analyzed to identify how behaviors lead to different consequences.
These individual experiences are then aggregated by an LLM to extract generalizable textual principles.
Unlike reasoning- and reflection-based approaches which typically provide sample-specific guidance, these principles can be reused across different situations to guide future decisions~\cite{expel}, as illustrated in \cref{fig:teaser}.
Furthermore, the extracted knowledge can be converted into training supervision and internalized into the policy, which enables cumulative improvement as new experiences are acquired~\cite{opcd}.
This training paradigm provides richer guidance beyond scalar rewards~\cite{llm-as-a-coach} and reduces reliance on hand-crafted reward shaping~\cite{perils,reward_misdesign}.

However, applying experience learning to autonomous driving presents unique challenges.
Driving trajectories encode structured motion information that language models struggle to interpret.
Moreover, strong temporal dependencies of driving behaviors and the scarcity of informative driving scenarios complicate reusable experience extraction.
To this end, we develop a three-stage pipeline to extract reusable driving knowledge from on-policy rollouts.
First, we augment failure rollouts with structured motion and outcome information and employ a VLM~\cite{qwen3.5} to extract frame-level experiences.
These local experiences are then consolidated across each clip into a small set of non-redundant, reusable driving principles.
Finally, we validate these principles via experience-conditioned re-rollouts and retain only those that boost driving performance beyond a predefined threshold.
This pipeline yields reliable, reusable driving experiences for subsequent experience utilization.

To effectively utilize and internalize driving experience, we propose \thename{}, an experience learning framework for autonomous driving that enables iterative policy improvement.
\thename{} consists of two training components: experience-guided SFT (EgSFT) and experience internalization.
EgSFT incorporates extracted driving experiences as additional context and fine-tunes the policy for planning.
This enables the policy to leverage explicit experience to improve planning performance.
Experience internalization adopts on-policy context distillation~\cite{opcd} to transfer planning advantages of experience-conditioned policies into the policy without explicit experience inputs.
To further enable continual improvement, we organize these two components into a two-stage training strategy.
The first stage establishes the policy's experience utilization capability using EgSFT.
The second stage alternates between EgSFT and experience internalization, with experience data refreshed in each round to progressively generate and internalize experience-driven gains.
Through this iterative process, \thename{} accumulates performance gains from experience while requiring no additional experience inputs at inference time.

We conduct extensive experiments on the Senna-2~\cite{senna-2}, NAVSIM v2~\cite{navsimv2}, and HUGSIM~\cite{hugsim} benchmarks.
\thename{} consistently improves planning performance across diverse evaluation settings, reducing FDE by 7.5\% and CR by 3.1\% on Senna-2 while achieving an EPDMS of 90.6 on NAVSIM v2.
In zero-shot closed-loop evaluation on HUGSIM, DriveEL improves PDMS by 5.7 points and HD-Score by 2.6 points over existing methods.
Compared with reward-based methods, \thename{} achieves greater performance gains, demonstrating the effectiveness of experience learning for driving policy optimization.
Furthermore, \thename{} outperforms reasoning- and reflection-based methods and achieves sustained improvements through iterative experience extraction and internalization.
These results establish experience learning as a promising paradigm for continuously improving autonomous driving policies.

The contributions are summarized as follows:
\begin{itemize}
\item We introduce the first experience learning framework for autonomous driving, with a tailored pipeline that extracts reusable driving principles from on-policy trajectories through structured analysis and validation.
\item We propose a novel two-stage training strategy that establishes experience utilization through experience-guided SFT and internalizes experience advantages through alternating training for continual policy improvement.
\item Extensive experiments demonstrate superior performance and highlight the advantages of experience learning over reward-based methods and alternative learning contexts.
\end{itemize}

\section{Related Work}
\label{sec:related-work}

\subsection{Driving VLAs}
With the advancement of vision language models (VLMs) \cite{qwen3vl,qwen3.5,infinitevl,mf}, autonomous driving research has increasingly shifted from end-to-end driving models toward vision-language-action (VLA) models.
While end-to-end methods \cite{uniad,vad,vadv2,diffusiondrive} map sensor observations to planned trajectories, driving VLAs~\cite{opendrivevla,senna,unidrivevla} further incorporate reasoning into driving decisions.
Beyond imitation learning, recent studies~\cite{recogdrive,autovla,senna-2,alphadrive} have explored reinforcement learning methods to improve driving policies.
Other works~\cite{drivevlaw0,driveworldvla,vlaworld} integrate world models~\cite{drivelaw,epona} to capture future scene evolution and enhance planning.
Despite these advances, enabling driving policies to improve beyond initial training continuously remains challenging.

\subsection{Experience Learning}
Experience learning aims to let agents accumulate experience from their actions and outcomes and leverage it to continuously improve decision-making~\cite{ExperienceLearning}.
Early studies leveraged in-context mechanisms, including reflection, memory, and experience retrieval, to accumulate and reuse experience~\cite{reflexion,expel,flex,early_exp}.
With advances in On-Policy Distillation (OPD)~\cite{minillm,gkd,opd} and On-Policy Self-Distillation (OPSD)~\cite{opsd,sdpo,sdft,sdzero}, recent works have explored internalizing experience into model parameters via context distillation~\cite{opcd,OEL,ExpInternalization}.
Furthermore, studies have shown that distilling reusable textual experience provides richer learning signals than reinforcement finetuning using scalar rewards~\cite{llm-as-a-coach,l2c}.
These advances offer a promising direction for continual improvement through experience, beyond supervised learning and reinforcement learning paradigms.

\begin{figure*}[t]
    \centering
    \includegraphics[width=0.98\textwidth]{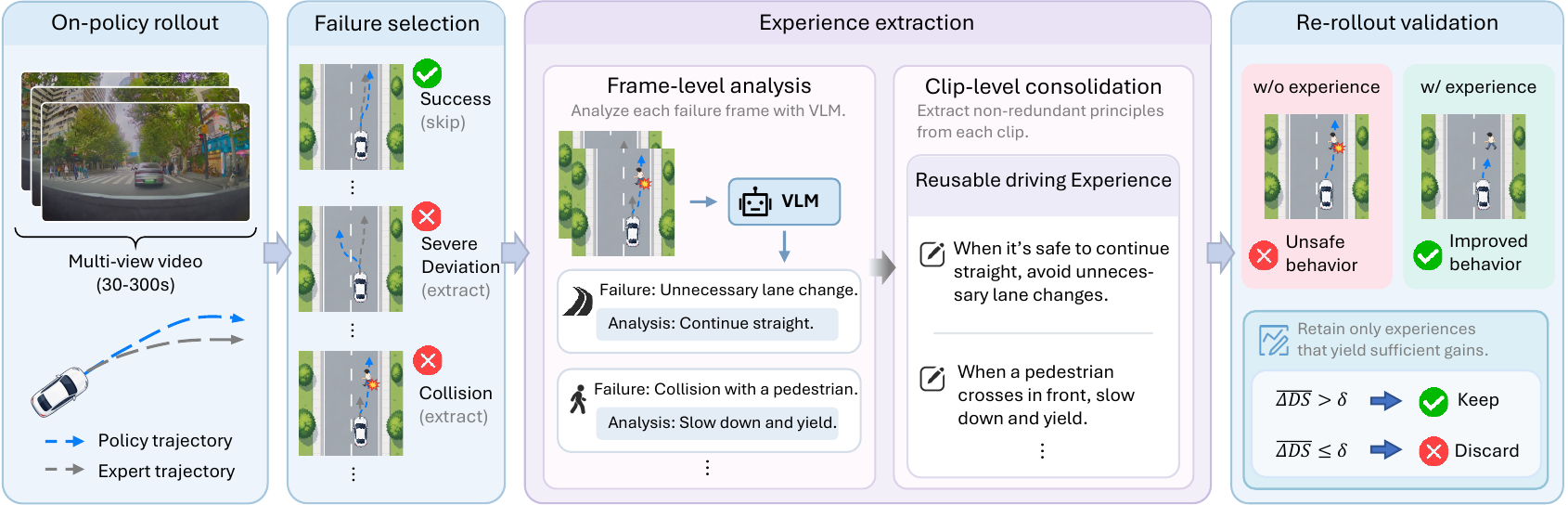}
    \vspace{-3pt}
    \caption{\textbf{Overview of the driving experience extraction pipeline.} The pipeline includes frame selection, structured frame-level analysis, clip-level consolidation, and effectiveness validation to extract reusable driving experiences from on-policy rollouts. DS: driving score.}
    \label{fig:exp-extract}
    \vspace{-5pt}
\end{figure*}

\subsection{Leveraging Context in Driving VLAs}
Driving VLAs increasingly leverage reasoning and feedback to improve planning.
Early works employ structured reasoning and Chain-of-Thought (CoT)~\cite{cot} to enhance driving understanding and planning~\cite{drivelm,drivevlm,drivecot,alphadrive}.
Other studies use counterfactual reasoning and self-reflection to refine driving decisions~\cite{counterfactualvla,ReflectDrive,IRRDrive,elfvla}.
However, additional context generation incurs inference overhead.
Feedback-guided methods~\cite{FeD,autodriver2} instead use language feedback or reasoning traces for policy training.
Nevertheless, recent studies~\cite{ExpInternalization} suggest that sample-specific corrections may not yield persistent, reusable knowledge.
\thename{} extracts reusable experience from evaluated planning failures and internalizes it into the policy, enabling improved planning without additional inference-time context.

\section{Method}
\label{sec:method}

We present \thename{}, an experience learning framework for iterative driving policy improvement.
We develop an experience extraction pipeline to acquire reusable driving knowledge (\cref{sec:experience-extraction}).
These experiences are utilized through experience-guided SFT (EgSFT, \cref{sec:eg-sft}) and internalized via on-policy context distillation (\cref{sec:internalization}).
Finally, we organize these components into a two-stage training strategy for continual policy improvement (\cref{sec:training-strategy}).

\subsection{Driving Experience Extraction}
\label{sec:experience-extraction}

Driving experience learning presents unique challenges.
VLMs struggle to interpret structured action information in driving decisions, while temporal and scenario-level redundancy complicates the identification of valuable experiences.
To address these challenges, we develop an experience extraction pipeline comprising frame selection, structured frame-level analysis, clip-level consolidation, and effectiveness validation, as illustrated in \cref{fig:exp-extract}.

We first collect on-policy rollouts from the current driving policy and select failure frames based on planning outcomes, such as collisions or severe trajectory deviations.
Successful frames are excluded to reduce redundant analysis.
For each selected frame, we augment visual observations with structured action information that explicitly describes the planned behavior and its consequences.
Specifically, we provide the trajectory coordinates at each time step, consecutive coordinate differences, deviations from the reference trajectory, collision risk, and final position.
Based on these motion cues, a VLM produces a four-part analysis comprising scene description, identified problem, preferred behavior, and experience summary.
The complete analysis template is provided in the supplementary material.

Frame-level analyses within a driving clip often reflect similar decision errors, which introduces temporal redundancy.
To address this, we perform clip-level consolidation that leverages the four-part analyses to identify overlapping experiences across frames.
Specifically, the VLM compares scene descriptions, identified problems, and preferred behaviors to detect redundancy, and retains only the experience statements from non-redundant analyses.
We limit the final output to at most three reusable experiences per clip.

Informative long-tail cases are scarce, and extracted experiences thus may not improve planning performance.
We therefore validate candidate experiences via experience-conditioned re-rollouts with the current policy to filter out ineffective experiences.
Specifically, we compare the average driving scores, \eg, PDMS, over each clip with and without experience context, and retain only experiences whose improvements exceed a predefined threshold $\delta$.

The pipeline transforms failure rollouts into concise, reusable experiences.
These validated experiences provide explicit guidance for subsequent experience-based training.
Full prompts are provided in supplementary materials.

\begin{figure*}[t]
    \centering
    \includegraphics[width=0.98\textwidth]{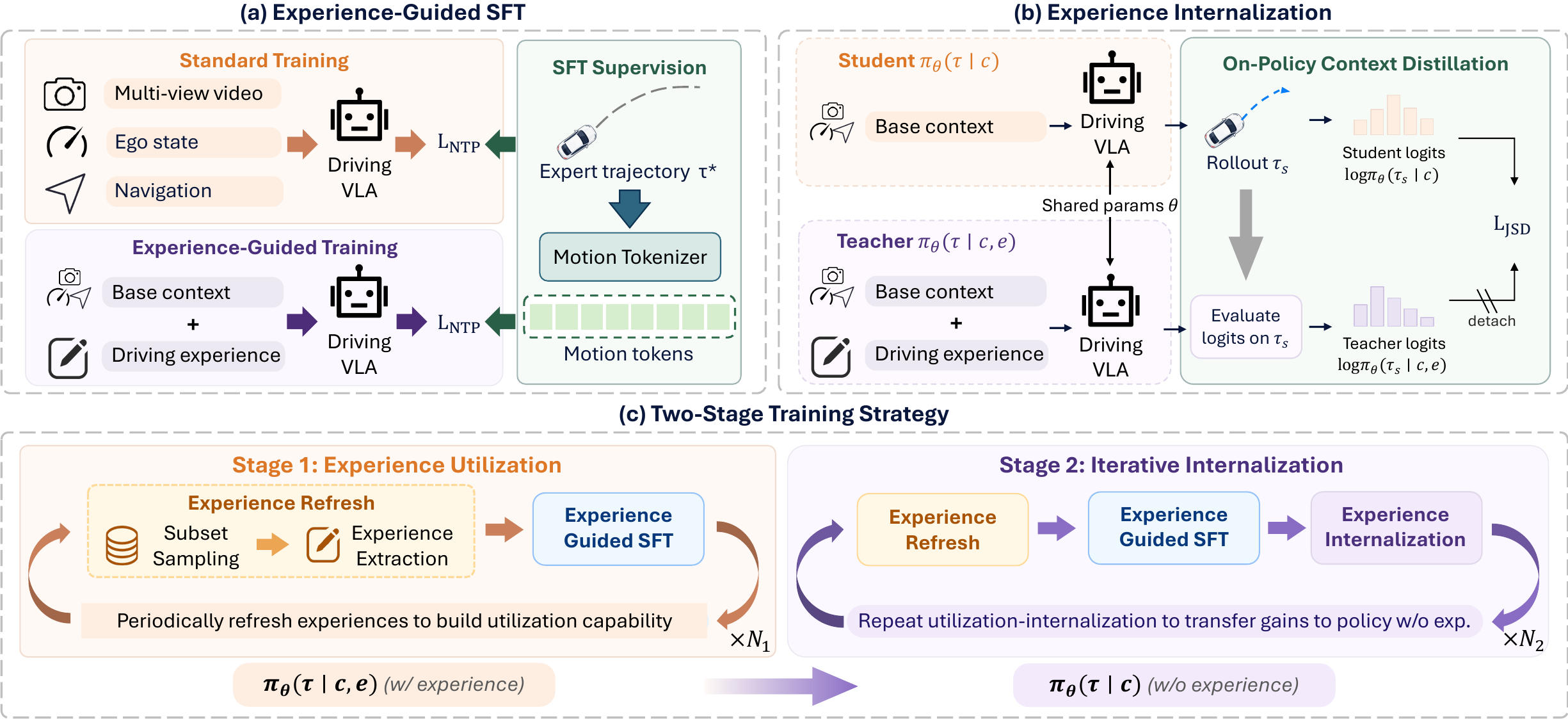}
    \vspace{-3pt}
    \caption{\textbf{Overview of the training strategy.} (a) EgSFT learns experience-guided planning through mixed-context training. (b) EI internalizes experience-guided capabilities into the experience-free policy via OPCD. (c) The two-stage strategy establishes experience utilization in Stage 1 and iteratively builds and internalizes planning advantages in Stage 2.}
    \label{fig:training}
    \vspace{-7pt}
\end{figure*}

\subsection{Experience-guided SFT}
\label{sec:eg-sft}

To enable driving VLAs to leverage extracted experiences for improved planning, we introduce experience-guided supervised finetuning (EgSFT), as shown in \cref{fig:training}(a).
The original VLA autoregressively predicts motion tokens from driving context, including visual observations and navigation commands.
In EgSFT, we prepend driving experiences as additional context in the input prompt to guide the policy to plan according to the driving principles in these experiences.
To prevent forgetting experience-free planning capabilities, we adopt mixed-context training, where experience context is included with probability $\rho$.
The model is optimized with cross-entropy loss on expert demonstrations:

{\vspace{-7pt}\footnotesize
\begin{equation}
    \mathcal{L}_{\mathrm{EgSFT}}
    = -\mathbb{E}_{c,e,\tau}
    \left[
        \rho \log \pi_\theta(\tau \mid c,e)
        + (1-\rho) \log \pi_\theta(\tau \mid c)
    \right],
\end{equation}
}%
where $c$, $e$, $\tau$, and $\rho$ denote the driving content inputs, the experience context, the expert motion token sequence, and the proportion of experience-guided samples, respectively.

\subsection{Experience Internalization}
\label{sec:internalization}

Although EgSFT improves planning through experience guidance, its benefits remain dependent on additional context.
To this end, we develop experience internalization training (EI) to transfer these gains to the experience-free policy, as illustrated in \cref{fig:training}(b).

Our approach is built upon on-policy context distillation~\cite{opcd}, which transfers in-context capabilities to a student without access to the additional context through on-policy distillation (OPD)~\cite{opd}.
Specifically, given driving content inputs $c$ and validated experiences $e$, we first autoregressively sample a motion token sequence $\hat{\tau}$ from the experience-free policy $\pi_\theta(\cdot\mid c)$.
We then apply teacher forcing to obtain the token-level distributions $\pi_\theta(\cdot\mid c,\hat{\tau}_{<t})$ and $\pi_\theta(\cdot\mid c,e,\hat{\tau}_{<t})$ from the experience-free student and experience-conditioned teacher, respectively.
The two policies share identical model parameters and inputs, except that the teacher additionally receives the validated experience context.
We stop gradients through the teacher branch and optimize only the student.
We adopt Jensen-Shannon divergence (JSD)~\cite{jsd} to align their distributions, with the objective defined as

{\vspace{-7pt}\footnotesize
\begin{equation}
    \mathcal{L}_{\mathrm{EI}}
    = \mathbb{E}_{c,e,\hat{\tau}}
    \left[
        \mathrm{JSD}\Big(\pi_\theta(\cdot\mid c,\hat{\tau}_{<t}) \;\|\; \pi_\theta(\cdot\mid c,e,\hat{\tau}_{<t})\Big)
    \right].
\end{equation}
}%

Since optimization uses on-policy samples from the experience-free policy, our training process better matches the motion distribution at inference time~\cite{gkd}.
Ultimately, it internalizes experience-guided planning capabilities without requiring explicit experience context.

\begin{table*}[t]
    \centering
    \tablestyle{7pt}{0.95}
    \caption{\textbf{Performance on the NAVSIM v2 \texttt{navtest} Benchmark.} The best and second-best results are highlighted in \textbf{bold} and \underline{underlined}, respectively. Our method achieves the best performance in NC, TL, LK, and EPDMS metrics.}
    \label{tab:navsimv2}
    \vspace{-2pt}
    \begin{tabular}{lcccccccccc}
        \toprule
        Method                               & NC $\uparrow$ & DAC $\uparrow$ & DDC $\uparrow$ & TL $\uparrow$ & EP $\uparrow$ & TTC $\uparrow$ & LK $\uparrow$ & HC $\uparrow$ & EC $\uparrow$ & EPDMS $\uparrow$ \\
        \midrule
        DiffusionDrive~\cite{diffusiondrive} & 98.2          & 95.9           & 99.4           & 99.8          & 87.5          & 97.3           & 96.8          & 98.3          & 87.7          & 84.5             \\
        ResAD~\cite{resad}                   & 97.8          & 97.2           & 99.5           & 99.8          & \underline{88.2}          & 96.9           & 97.0          & \underline{98.4}          & \underline{88.2}          & 85.5             \\
        ReCogDrive~\cite{recogdrive}         & 98.3          & 95.2           & 99.5           & 99.8          & 87.1          & 97.5           & 96.6          & 98.3          & 86.5          & 83.6             \\
        DriveVLA-W0~\cite{drivevlaw0}        & 98.5          & \textbf{99.1}           & 98.0           & 99.7          & 86.4          & 98.1           & 93.2          & 97.9          & 58.9          & 86.1             \\
        Senna-2~\cite{senna-2}               & 98.5          & 97.8           & 99.5           & 99.8          & 88.1          & 97.5           & 97.0          & \textbf{98.6}          & \textbf{88.4}          & 86.6             \\
        DriveWorld-VLA~\cite{driveworldvla}  & 98.6          & \textbf{99.1}           & \underline{99.6}           & 99.8          & 87.4          & 97.9           & 97.0          & 97.8          & 78.6          & 86.8             \\
        ELF-VLA~\cite{elfvla}                & 98.9          & 98.1           & 99.4           & 99.8          & \textbf{88.5}          & 98.4           & 96.9          & 98.3          & 87.2          & 87.1             \\
        Coworld-VLA~\cite{coworldvla}           & \underline{99.1}          & 97.0           & \underline{99.6}           & \textbf{99.9}          & 87.8          & 98.5           & 97.7          & 98.2          & 86.2          & 90.0             \\
        DriveWLA~\cite{drivewla}               & 98.8          & 97.8           & \textbf{99.7}           & \textbf{99.9}          & 87.4          & \textbf{98.8}           & \underline{97.8}          & \underline{98.4}          & 82.5          & \underline{90.1}             \\
        \rowcolor{gray!12}
        \textbf{Ours}                        & \textbf{99.3}              &  97.5           & \underline{99.6}           & \textbf{99.9}          & 87.5          & \underline{98.7}           & \textbf{98.1}          & 98.3          & 85.4          & \textbf{90.6}             \\
        \bottomrule
    \end{tabular}
    \vspace{-3pt}
\end{table*}

\begin{table*}[t]
\tablestyle{6pt}{0.95}
{
\caption{\textbf{Zero-shot closed-loop evaluation on HUGSIM.} The best and second-best results are highlighted in \textbf{bold} and \underline{underlined}, respectively. Our method outperforms existing approaches across both PDMS and HD-Score metrics.}
\label{tab:hugsim}
\vspace{-2pt}
\begin{tabular}{lccccccccccc}
\toprule
\multirow{2}{*}[-0.5ex]{{Method}}        &
\multirow{2}{*}[-0.5ex]{{NC$\uparrow$}}          &
\multirow{2}{*}[-0.5ex]{{DAC$\uparrow$}}         &
\multirow{2}{*}[-0.5ex]{{TTC$\uparrow$}}         &
\multirow{2}{*}[-0.5ex]{{COM$\uparrow$}}         &
\multirow{2}{*}[-0.5ex]{{PDMS$\uparrow$}}        &
\multirow{2}{*}[-0.5ex]{{RC$\uparrow$}}          &
\multicolumn{5}{c}{{HD-Score$\uparrow$}} \\
\cmidrule(lr){8-12}
                         &               &               &               &               &               &               &
{Easy}        & {Medium}      & {Hard}        & {Extreme}     & {Average}     \\
\midrule
VAD~\cite{vad}           & 41.2             & 90.3          & 28.0          & \underline{95.3}          & 28.3          & 30.1          &
42.0          & 8.5           & 7.7           & 6.3           & 13.9          \\
UniAD~\cite{uniad}       & 65.6             & 93.2          & 51.6          & 66.3          & 49.4          & 43.8          &
64.0          & 37.2          & 21.0          & 6.3           & 31.2          \\
LTF~\cite{transfuser}    & 44.3             & 92.8          & 37.5          & 94.8          & 36.5          & 38.0          &
66.1          & 15.5          & 12.0          & 11.7          & 23.1          \\
DrivoR~\cite{drivor}     & 52.2             & \underline{95.6}          & 46.2          & 93.9          & 44.8          & 47.2          &
\underline{78.0}          & 29.1          & 20.0          & \underline{14.1} & 32.5          \\
DriveWLA~\cite{drivewla} & \underline{65.8} & 95.1          & \underline{59.3}          & 75.8          & \underline{54.9}          & \textbf{55.0}          &
73.9          & \underline{47.9}          & \textbf{31.4}          & \textbf{15.9}          & \underline{41.5}          \\
\rowcolor{gray!12}
\textbf{Ours}      & \textbf{66.9}    & \textbf{97.0} & \textbf{61.4} & \textbf{96.4} & \textbf{60.6} & \underline{53.9} &
\textbf{83.9} & \textbf{54.5} & \underline{29.1} & 11.3          & \textbf{44.1} \\
\bottomrule
\end{tabular}
\vspace{-5pt}
}
\end{table*}

\subsection{Iterative Training Strategy}
\label{sec:training-strategy}

To achieve continuous policy improvement, we develop a two-stage iterative training strategy, as shown in \cref{fig:training}(c).
Stage 1 establishes the policy's ability to utilize explicit experiences for trajectory planning.
Stage 2 continuously establishes experience-guided planning advantages and transforms them into the policy's inherent decision-making.

\paragraph{Stage 1: Experience Utilization}
We employ EgSFT with periodic experience refresh to establish the policy's ability to leverage explicit driving experiences.
Specifically, after a fixed number of EgSFT iterations, we sample a subset of training scenarios and perform on-policy rollouts with the updated policy to re-extract and validate experiences for subsequent training.
This periodic refresh keeps the experiences relevant to the evolving policy and progressively strengthens its experience utilization capabilities.

\paragraph{Stage 2: Iterative Experience Internalization}
We adopt an iterative training strategy to continuously establish and internalize experience-guided planning advantages.
In each round, we first refresh experiences using the updated policy and then leverage them to enhance experience-conditioned planning through EgSFT.
We subsequently internalize these gains into the experience-free policy through EI.
By repeating this cycle, we progressively improve the policy's planning capabilities without explicit experience guidance.

Our two-stage training strategy effectively combines experience utilization and iterative internalization, enabling the policy to progressively learn from its own driving experiences and improve its performance without relying on explicit experience guidance.

\section{Experiments}
\label{sec:experiments}

\subsection{Experimental Setup}

\paragraph{Benchmarks and metrics}
We evaluate \thename{} on the Senna-2~\cite{senna-2}, NAVSIM v2~\cite{navsimv2}, and HUGSIM~\cite{hugsim} benchmarks.
We adopt the evaluation protocol of Senna-2~\cite{senna-2} and report open-loop planning performance using collision rate (CR), final displacement error (FDE), and average displacement error (ADE).
We evaluate \thename{} on NAVSIM v2~\cite{navsimv2} to assess pseudo closed-loop driving performance using the Extended Predictive Driver Model Score (EPDMS) as the evaluation metric.
Finally, we evaluate \thename{} on HUGSIM~\cite{hugsim} to assess zero-shot closed-loop driving performance, reporting both PDMS and HD-Score metrics.

\paragraph{Implementation Details}
We use Qwen3.5-2B~\cite{qwen3.5} as the base model and follow the two-stage training strategy described in \cref{sec:training-strategy} and maintain comparable training budgets across different methods.
Additional details on model architectures, training configurations, datasets, and evaluation protocols are provided in the supplementary material.

\begin{table}[t]
    \tablestyle{6pt}{0.95}
    \caption{\textbf{Comparisons of open-loop performance with existing methods on the Senna-2 benchmark~\cite{senna-2}.}}
    \label{tab:ol-comparison}
    \vspace{-2pt}
    \begin{tabular}{lccc}
        \toprule
        Method                       & FDE (m) $\downarrow$ & ADE (m) $\downarrow$ & CR(\%) $\downarrow$ \\
        \midrule
        TransFuser~\cite{transfuser} & 0.844                & 0.297                & 0.981               \\
        VAD~\cite{vad}               & 0.722                & 0.262                & 0.621               \\
        GenAD~\cite{genad}           & 0.806                & 0.290                & 0.520               \\
        ResAD~\cite{resad}           & 0.634                & 0.234                & 0.378               \\
        Senna~\cite{senna}           & 0.633                & 0.236                & 0.294               \\
        Senna-2~\cite{senna-2}       & 0.597                & 0.225                & 0.288               \\
        \rowcolor{gray!12}
        \textbf{Ours}                & \textbf{0.552}       & \textbf{0.205}       & \textbf{0.279}      \\
        \bottomrule
    \end{tabular}
    \vspace{-7pt}
\end{table}

\subsection{Main Results}
We compare our method with existing driving methods to evaluate its planning performance.
We further conduct experiments to demonstrate that experience provides more effective training signals than rewards.

\paragraph{Comparison with existing methods}
We compare our method with existing methods across open-loop, pseudo closed-loop, and closed-loop evaluation benchmarks.
We report results on the Senna-2 benchmark in ~\cref{tab:ol-comparison}.
\thename{} achieves relative reductions of 7.5\%, 8.9\%, and 3.1\% in FDE, ADE, and CR, respectively, compared with existing methods.
On NAVSIM v2, as shown in \cref{tab:navsimv2}, \thename{} achieves an EPDMS of 90.6, surpassing the previous best result by 0.5 points.
Notably, \thename{} outperforms leading reasoning-based~\cite{drivewla} and reflection-based~\cite{elfvla} methods, which highlights the advantages of experience learning over alternative context designs.
Furthermore, on the closed-loop HUGSIM benchmark~\cref{tab:hugsim}, \thename{} outperforms existing methods by 5.7 points in PDMS and 2.6 points in HD-Score.
These results demonstrate that learning from driving experiences consistently improves planning performance across diverse evaluation settings.

\begin{table}[t]
    \tablestyle{5pt}{1.0}
    \caption{\textbf{Comparisons with reward-based methods on the Senna-2 benchmark~\cite{senna-2}.} RS: Rejection sampling. DS: Driving score. LLM: LLM as a judge.}
    \label{tab:reward}
    \vspace{-2pt}
    \begin{tabular}{lccc}
        \toprule
        Method                           & FDE (m) $\downarrow$ & ADE (m) $\downarrow$ & CR(\%) $\downarrow$ \\
        \midrule
        RS+DS~\cite{rejective_sampling}  & 0.610                & 0.228                & 0.332               \\
        RS+LLM~\cite{rejective_sampling} & 0.584                & 0.217                & 0.308               \\
        GRPO+DS~\cite{grpo}              & 0.610                & 0.225                & 0.318               \\
        GRPO+LLM~\cite{grpo}             & 0.592                & 0.218                & 0.307               \\
        \rowcolor{gray!12}
        \textbf{Ours}                    & \textbf{0.552}       & \textbf{0.205}       & \textbf{0.279}      \\
        \bottomrule
    \end{tabular}
    \vspace{-3pt}
\end{table}

\begin{figure}[t]
    \centering
    \includegraphics[width=\columnwidth]{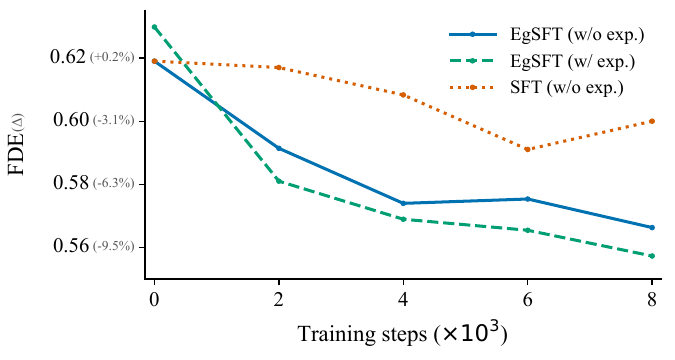}
    \caption{\textbf{Scaling behavior of Stage 1.} Comparison between standard SFT and EgSFT under the same training budget. EgSFT achieves greater FDE reductions with experience guidance and also improves the experience-free policy.}
    \label{fig:experience-guided-sft-curve}
    \vspace{-5pt}
\end{figure}

\paragraph{\thename{} outperforms reward-based methods}
To investigate whether experience learning provides more effective training signals than reward-based methods, we compare \thename{} with rejection sampling (RS)~\cite{rejective_sampling} and group relative policy optimization (GRPO)~\cite{grpo} on the Senna-2 benchmark.
For both methods, we consider two reward designs, namely a predefined driving score (DS) and LLM-as-a-Judge (LLM).
All methods share the same initial policy and comparable training budgets.
As shown in \cref{tab:reward}, \thename{} achieves the best performance, with relative reductions of 5.5\%, 5.5\%, and 9.1\% in FDE, ADE, and CR compared with the best reward-based results for each metric.
Although LLM-as-a-Judge provides more flexible semantic evaluations, it still falls short of \thename{}.
These results demonstrate that extracting reusable driving experience provides more effective supervision than reducing behavioral feedback to scalar rewards.

\subsection{Scaling up Experience Learning}

We investigate the scaling behavior of \thename{} as training progresses and new experiences are collected.
We first examine whether experience guidance enables more effective learning under increasing training budgets, and then analyze how iterative training sustains continual improvement.

\begin{figure}[t]
    \centering
    \includegraphics[width=\columnwidth]{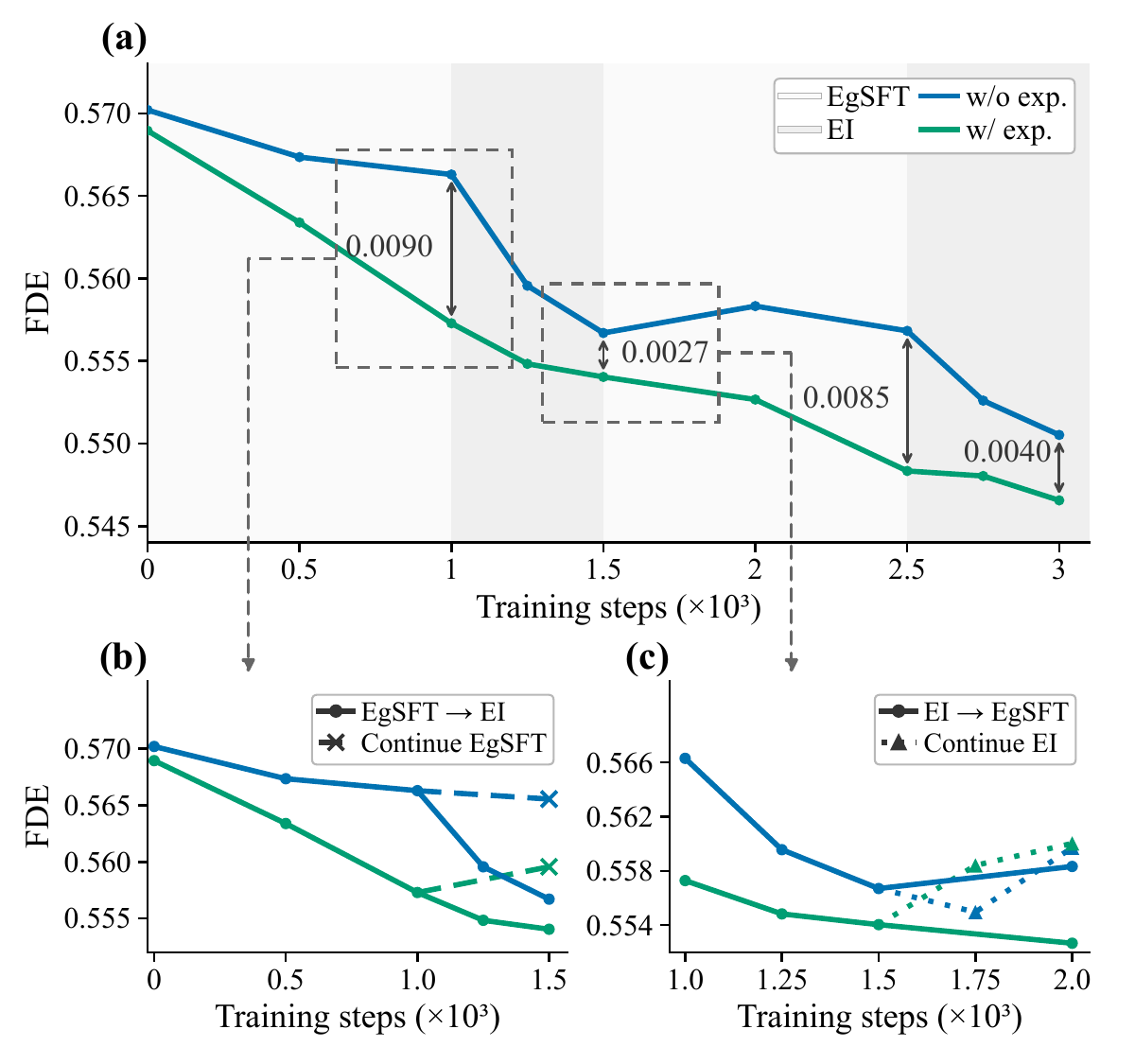}
    \caption{\textbf{Continual improvement through iterative experience learning.} (a) Training dynamics during alternating EgSFT and EI. Dashed boxes highlight the training segments examined in (b) and (c). (b) Switching from EgSFT to EI versus continued EgSFT. (c) Switching from EI to EgSFT versus continued EI.}
    \label{fig:loop-switch-detail}
    \vspace{-5pt}
\end{figure}

\paragraph{Scaling with experience-guided training}
We compare Stage 1 with standard SFT under the same training budget.
As shown in \cref{fig:experience-guided-sft-curve}, EgSFT achieves a 12.8\% relative reduction in FDE with experience guidance after 8K steps.
Without experience guidance, it still achieves an 8.6\% reduction and outperforms standard SFT by 5.4\%.
These results demonstrate that experience guidance enables more effective learning as the training budget increases, while these gains also transfer to the experience-free policy.

\paragraph{Iterative training enables continual improvement}
We further investigate whether experience learning can sustain continual improvement via iterative training in Stage 2.
As shown in \cref{fig:loop-switch-detail}(a), alternating EgSFT and EI progressively improves both experience-guided and experience-free policies.
EgSFT establishes a new experience advantage, while EI internalizes these gains and reduces the FDE gap for the experience-guided and experience-free policies from 0.0090 to 0.0027 and 0.0085 to 0.0040 in the two respective round\textbf{s}.
To examine whether these gains can be obtained by simply extending each training phase, we compare alternating training with continued EgSFT or EI.
In \cref{fig:loop-switch-detail}(b), extended EgSFT brings limited gains to the experience-free policy.
Also, \cref{fig:loop-switch-detail}(c) shows that prolonged EI degrades performance as the experience advantage vanishes or even finally reverses.
Switching back to EgSFT restores this advantage and enables further internalization.
These findings suggest that sustained improvement requires repeated establishment and internalization of experience advantages, rather than merely extending a single training phase.

\subsection{Ablation Studies}
We conduct ablation studies to evaluate the contributions of our two-stage training strategy and experience extraction pipeline.
Further analyses of the EgSFT and EI configurations are provided in the supplementary material.

\begin{table}[t]
    \tablestyle{6.2pt}{1.0}
    \caption{\textbf{Ablation study of the experience extraction pipeline on the Senna-2 benchmark~\cite{senna-2}.} FS: failure frame selection, CC: clip-level consolidation, RV: re-rollout validation.}
    \label{tab:exp-extraction-ablation}
    \vspace{-2pt}
    \begin{tabular}{ccc|ccc}
        \toprule
        FS        & CC        & RV        & FDE (m) $\downarrow$ & ADE (m) $\downarrow$ & CR(\%) $\downarrow$ \\
        \midrule
                  & \ding{51} & \ding{51} & 0.594                & 0.220                & 0.334               \\
        \ding{51} &           & \ding{51} & 0.590                & 0.219                & 0.317               \\
        \ding{51} & \ding{51} &           & 0.591                & 0.220                & 0.320               \\
        \rowcolor{gray!12}
        \ding{51} & \ding{51} & \ding{51} & \textbf{0.585}       & \textbf{0.218}       & \textbf{0.310}      \\
        \bottomrule
    \end{tabular}
    \vspace{-2pt}
\end{table}

\begin{table}[t]
    \tablestyle{3.5pt}{1.0}
    \caption{\textbf{Ablation study of training stages on the Senna-2 benchmark~\cite{senna-2}.} Stage 1 and Stage 2 denote the respective training phases, with Stage 2 consisting of a single EgSFT-EI cycle by default. Repeat denotes iterative EgSFT-EI cycles within Stage 2. All results are evaluated without experience guidance.}
    \label{tab:training-stages-ablation}
    \vspace{-2pt}
    \small
    \begin{tabular}{ccc|ccc}
        \toprule
        Stage 1   & Stage 2   & Repeat    & FDE (m) $\downarrow$ & ADE (m) $\downarrow$ & CR (\%) $\downarrow$ \\
        \midrule
        \ding{51} &           &           & 0.566                & 0.209                & 0.314                \\
                  & \ding{51} &           & 0.587                & 0.218                & 0.320                \\
        \ding{51} & \ding{51} &           & 0.559                & 0.208                & 0.285                \\
        \rowcolor{gray!12}
        \ding{51} & \ding{51} & \ding{51} & \textbf{0.552}       & \textbf{0.205}       & \textbf{0.279}       \\
        \bottomrule
    \end{tabular}
    \vspace{-2pt}
\end{table}

\paragraph{Experience extraction pipeline}
We ablate components of our experience extraction pipeline, including failure frame selection (FS), clip-level consolidation (CC), and re-rollout validation (RV).
All variants are evaluated with experience guidance after 2K Stage 1 steps.
As shown in \cref{tab:exp-extraction-ablation}, removing any component degrades performance.
In particular, removing FS increases CR by 8\%, which highlights the importance of identifying informative failures.
Removing CC or RV also leads to performance drops, which demonstrates the benefits of eliminating redundant and ineffective experiences.
These results validate the importance of each component in extracting high-quality driving experiences.

\paragraph{Training stages}
We ablate the two training stages and their iterative combination to assess their contributions.
As shown in \cref{tab:training-stages-ablation}, Stage 1 alone achieves an FDE of 0.566, while Stage 2 alone yields 0.587, which highlights the importance of establishing experience utilization before internalization.
Combining both stages reduces FDE to 0.559 and CR from 0.314\% to 0.285\%.
Repeating the Stage 2 cycle further improves FDE to 0.552 and CR to 0.279\%.
We further evaluate the contribution of each training stage on NAVSIM v2~\cite{navsimv2}.
As shown in \cref{tab:training-stages-ablation-navsim}, Stage 1 improves EPDMS from 87.0 to 90.2, while Stage 2 further increases EPDMS to 90.6.
These results validate the complementary roles of the two stages and their effectiveness in improving the experience-free policy.

\begin{table}[t]
    \tablestyle{15pt}{1.0}
    \caption{\textbf{Ablation study of training stages on the NAVSIM v2 benchmark~\cite{navsimv2}.} SFT denotes standard supervised fine-tuning, while Stage 1 and Stage 2 refer to the two training phases of \thename{}. All results are evaluated without experience guidance.}
    \label{tab:training-stages-ablation-navsim}
    \vspace{-2pt}
    \begin{tabular}{cccc}
        \toprule
        SFT       & Stage 1   & Stage 2   & EPDMS $\uparrow$ \\
        \midrule
        \ding{51} &           &           & 87.0             \\
        \ding{51} & \ding{51} &           & 90.2             \\
        \rowcolor{gray!12}
        \ding{51} & \ding{51} & \ding{51} & \textbf{90.6}    \\
        \bottomrule
    \end{tabular}
    \vspace{-2pt}
\end{table}

\begin{table}[t]
    \tablestyle{6pt}{1.0}
    \caption{\textbf{Ablation study of different learning contexts on the Senna-2 benchmark~\cite{senna-2}.} We report FDE (m) across training stages. Ctx. indicates whether the corresponding reasoning, reflection, or experience context is provided at inference time.}
    \label{tab:context-comp}
    \vspace{-2pt}
    \begin{tabular}{lcccc}
        \toprule
        \multirow{2}{*}[-1.0ex]{Context} & \multicolumn{2}{c}{Stage 1}     & \multicolumn{2}{c}{Stage 2  (w/o Ctx.)} \\
        \cmidrule(lr){2-3}\cmidrule(l{1pt}r{1pt}){4-5}
                                         & w/ Ctx.        & w/o Ctx.       & Round 1         & Round 2               \\
        \midrule
        Reasoning                        & 0.586          & 0.593          & 0.584           & 0.581                 \\
        Reflection                       & 0.585          & 0.589          & 0.582           & 0.575                 \\
        \rowcolor{gray!12}
        Experience                       & \textbf{0.581} & \textbf{0.588} & \textbf{0.576}  & \textbf{0.571}        \\
        \bottomrule
    \end{tabular}
    \vspace{-2pt}
\end{table}

\begin{figure*}[t]
    \centering
    \includegraphics[width=0.98\textwidth]{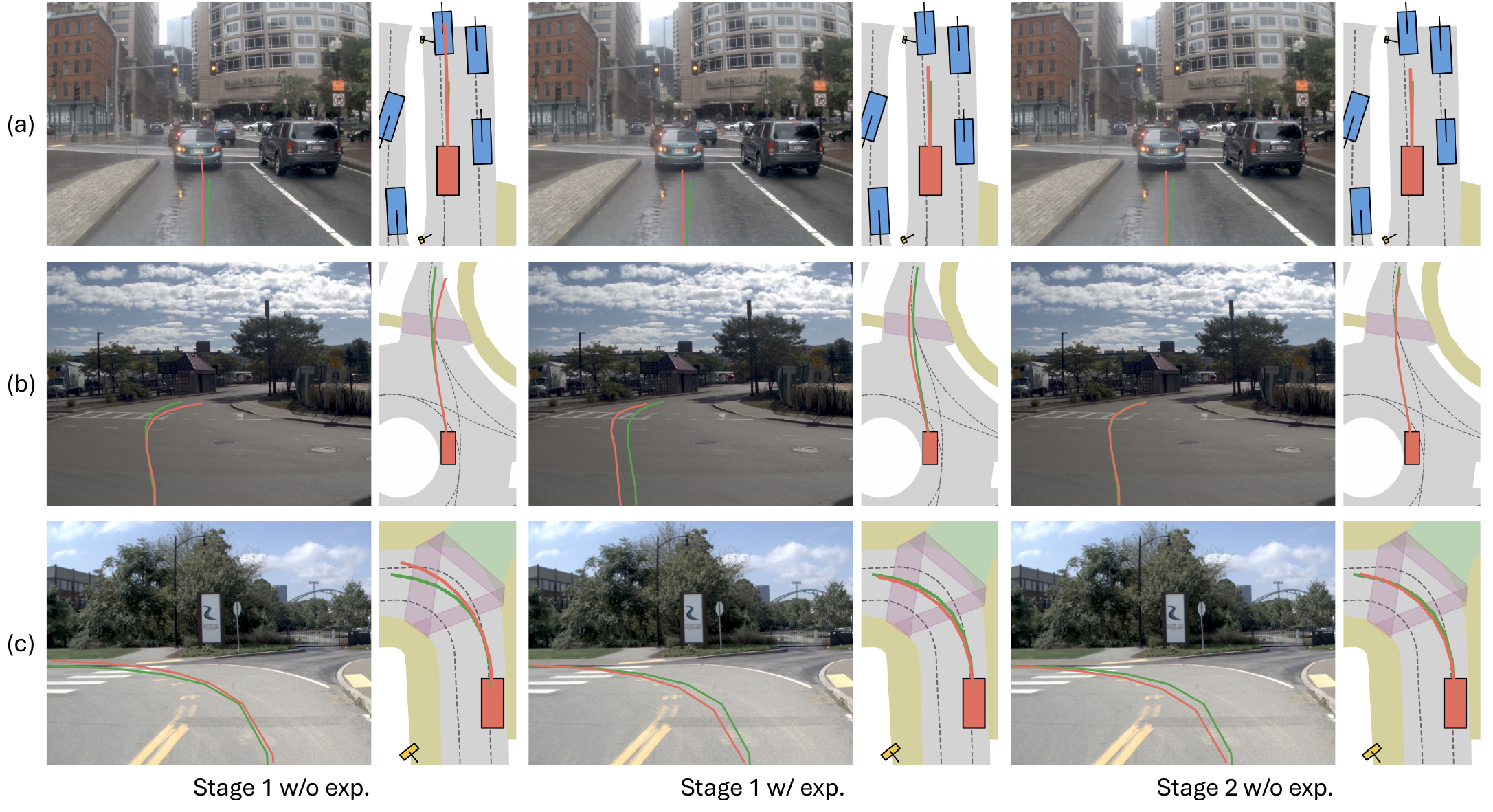}
    \vspace{-2pt}
    \caption{\textbf{Qualitative comparisons on NAVSIM v2~\cite{navsimv2}.} Stage 1 learns to utilize experience, while Stage 2 internalizes its benefits. From left to right: Stage 1 without experience, Stage 1 with experience, and Stage 2 without experience. Green trajectories: expert demonstration. Red trajectories: model predictions. (a) Scene: Rear-end Collision. Experience: When following a slowing vehicle, decelerate early to maintain a safe distance and avoid rear-end collisions. (b) Scene: Lane Adherence During Turning. Experience: When turning at an intersection, maintain lane continuity and avoid drifting into adjacent lanes. (c) Scene: Wide Turn. Experience: When turning at intersections, control the turning radius to stay within the drivable roadway and avoid encroaching onto sidewalks.}
    \label{fig:main-vis}
    \vspace{-2pt}
\end{figure*}

\paragraph{Learning contexts}
To evaluate the impact of different learning contexts, we compare reasoning, reflection, and experience as alternative contexts.
To reduce computational cost, we adopt a shorter training schedule than the main experiments while maintaining identical training strategies and budgets across all variants for fair comparison.
As shown in \cref{tab:context-comp}, experience achieves the lowest FDE after Stage 1, both with and without context guidance, which demonstrates its effectiveness in improving planning.
After two rounds of Stage 2, experience further reduces FDE to 0.571 without context, which outperforms both reasoning and reflection.
From Stage 1 to the end of Stage 2, experience achieves a 2.9\% relative FDE reduction, compared to 2.0\% and 2.4\% for reasoning and reflection, respectively.
These results demonstrate that experience not only provides more effective contextual guidance but also supports more effective internalization of the acquired knowledge.

\subsection{Qualitative Analysis}
We visualize planning results on NAVSIM v2~\cite{navsimv2} to illustrate the effectiveness of \thename{}.
As shown in \cref{fig:main-vis}, the Stage 1 policy without experience guidance exhibits planning failures, including rear-end collision, incorrect lane selection during turning, and sidewalk encroachment.
With the experience guidance, Stage 1 produces safer trajectories that better respect surrounding vehicles and road boundaries.
After Stage 2, the policy achieves similar improvements without experience input.
These results demonstrate that \thename{} effectively leverages reusable driving experiences to improve planning decisions and progressively internalizes these capabilities into the experience-free policy.

\section{Limitations and Future Work}
\label{sec:limitations}

\thename{} has two limitations that motivate future research.
First, although we evaluate \thename{} on closed-loop benchmarks, training remains open-loop.
Our experience extraction relies on comparison with reference trajectories, which limits its direct transfer to closed-loop training.
Future work could extend experience learning to closed-loop settings by extracting experiences directly from environmental feedback.
Second, while \thename{} periodically refreshes experiences as the policy evolves, it does not preserve accumulated knowledge across training iterations.
Future work could explore persistent experience memories to retain, refine, and integrate previously acquired driving principles.

\section{Conclusion}
\label{sec:conclusion}
In this paper, we present \thename{}, the first experience learning framework for driving policies to improve from their own on-policy experiences.
Unlike reward-based approaches, \thename{} provides richer contextual supervision for policy improvement by leveraging driving experiences from scenes, actions, and outcomes.
Our two-stage training strategy first establishes the ability to utilize experiences and then internalizes these advantages into the experience-free policy.
By iterating this process, \thename{} continuously establishes and internalizes new experience advantages to progressively improve driving capabilities.
Extensive experiments demonstrate strong planning performance across diverse evaluation settings, as well as the advantages of experience learning over reward-based methods and alternative learning contexts.
Our work establishes experience learning as a promising direction for driving policies to improve through their own experiences.

% \section*{LLM Usage Statement}
% As an integral component of the proposed \thename{} framework,  we used LLMs (Qwen3.5 series) in the proposed driving experience extraction pipeline to analyze driving trajectories and extract reusable driving principles.
% For the experiments and manuscript preparation, we also used LLMs to assist with code debugging, text polishing, and grammar checking (DeepSeek).
% All AI-assisted outputs were reviewed and validated by the authors, who take full responsibility for the technical content, experimental results, and conclusions of this work.

{\small
    \bibliographystyle{ieeenat_fullname}
    \bibliography{main}
}

\clearpage
\hypersetup{pageanchor=false}
\setcounter{page}{1}
\begingroup
\renewcommand{\thetitle}{DriveEL: Learning to Drive from Experience}
\maketitlesupplementary
\endgroup

\setcounter{section}{0}
\setcounter{figure}{0}
\setcounter{table}{0}
\setcounter{equation}{0}
\renewcommand{\thesection}{A\arabic{section}}
\renewcommand{\thesubsection}{\thesection.\arabic{subsection}}
\renewcommand{\thesubsubsection}{\thesubsection.\arabic{subsubsection}}
\renewcommand{\thefigure}{A\arabic{figure}}
\renewcommand{\thetable}{A\arabic{table}}
\renewcommand{\theequation}{A\arabic{equation}}
\renewcommand{\theHsection}{supp.section.\arabic{section}}
\renewcommand{\theHsubsection}{supp.section.\arabic{section}.\arabic{subsection}}
\renewcommand{\theHsubsubsection}{supp.section.\arabic{section}.\arabic{subsection}.\arabic{subsubsection}}
\renewcommand{\theHfigure}{supp.figure.\arabic{figure}}
\renewcommand{\theHtable}{supp.table.\arabic{table}}
\renewcommand{\theHequation}{supp.equation.\arabic{equation}}

\section{Overview}
We provide implementation details for \thename{} (\cref{sec:suppl_implementation_details}) and the prompts used for experience extraction (\cref{sec:suppl_prompts}).
Additional ablation studies examine the effects of prompt components, experience internalization hyperparameters, and coach model size (\cref{sec:suppl_ablation}).
We then provide discussions on how well driving experiences generalize across scenarios, how often they improve planning, and why guidance sometimes fails (\cref{sec:suppl_discussion}).
Qualitative examples illustrate how \thename{} extracts driving principles and how these principles influence planned trajectories (\cref{sec:suppl_qualitative}).

\section{Implementation Details}
\label{sec:suppl_implementation_details}
We provide detailed implementation information for \thename{} to facilitate reproducibility, including model architecture, training configuration, and evaluation protocol.

\subsection{Model Architecture}

We adopt Qwen3.5-2B~\cite{qwen3.5} as the base model for our driving policy and follow a fully autoregressive paradigm for motion prediction.
The model takes four historical images at 2 FPS sampled from the past 1.5 seconds, navigation instructions, and ego-vehicle speed as inputs.
Both navigation instructions and speed are represented as natural language text, with speed expressed in meters per second (m/s).

To represent driving trajectories within the autoregressive framework, we extend the original vocabulary with 4,096 discrete motion tokens.
We follow the discretization paradigm of MotionLM~\cite{motionlm,motionlm2} and employ a fixed-bin tokenizer to represent ego-centric planar motion in the $(x,y)$ space.
Each motion token corresponds to a 0.5-second trajectory segment.
The newly added token embeddings are initialized from a multivariate normal distribution whose mean and covariance are estimated from the original embeddings.
The model autoregressively predicts eight motion tokens for a four-second future horizon.
We use standard next-token prediction loss for training and greedy decoding for inference.
All model parameters, including the vision encoder and language model, are trainable.
No additional motion prediction head is introduced.

\begin{table}[t]
    \tablestyle{2pt}{1.0}
    \caption{\textbf{Training configurations for Senna-2 and NAVSIM v2.} We provide shared optimizer settings and the hyperparameters used in both training stages.}
    \label{tab:training-cfg}
    \vspace{-2pt}
    \begin{tabular}{lcc}
        \toprule
        \multicolumn{3}{c}{\emph{Common Configurations}}                                   \\
        \midrule
        \emph{Configuration}               & \multicolumn{2}{c}{\emph{Value}}                              \\
        Optimizer                   & \multicolumn{2}{c}{AdamW~\cite{adamw}}                 \\
        AdamW $\beta_1$             & \multicolumn{2}{c}{0.9}                                \\
        AdamW $\beta_2$             & \multicolumn{2}{c}{0.95}                              \\
        AdamW $\epsilon$            & \multicolumn{2}{c}{$1\times 10^{-8}$}                  \\
        weight decay                & \multicolumn{2}{c}{0.1}                                \\
        LR scheduler                & \multicolumn{2}{c}{cosine decay}                       \\
        Warmup ratio                & \multicolumn{2}{c}{0.1}                                \\
        \midrule
        \multicolumn{3}{c}{\emph{Stage 1: Experience Utilization}}                         \\
        \midrule
        \emph{Configuration}               & \emph{Senna-2}~\cite{senna-2} & \emph{NAVSIM v2}~\cite{navsim,navsimv2} \\
        Learning rate               & $1\times 10^{-6}$      & $1\times 10^{-6}$             \\
        Batch size                  & 1024                   & 64                            \\
        Training steps              & 8000                   & 2000                          \\
        Exp. injection ratio $\rho$ & 0.5                    & 0.5                           \\
        Exp. refresh interval       & 1000                   & 200                           \\
        \midrule
        \multicolumn{3}{c}{\emph{Stage 2: Iterative Internalization}}                      \\
        \midrule
        \emph{Configuration}               & \emph{Senna-2}~\cite{senna-2} & \emph{NAVSIM v2}~\cite{navsim,navsimv2} \\
        EgSFT learning rate        & $1\times 10^{-6}$      & $1\times 10^{-6}$             \\
        EgSFT batch size           & 1024                   & 64                            \\
        EgSFT training steps       & 1000                   & 200                           \\
        Exp. injection ratio $\rho$ & 0.5                    & 0.5                           \\
        EI learning rate            & $5\times 10^{-7}$      & $5\times 10^{-7}$             \\
        EI batch size               & 512                    & 64                            \\
        EI training steps           & 500                    & 50                            \\
        EI distillation temperature & 1                      & 1                             \\
        Exp. refresh interval       & 500                    & 50                            \\
        Rounds                      & 2                      & 2                             \\
        \bottomrule
    \end{tabular}
    \vspace{-7pt}
\end{table}

\subsection{Training Configuration}

We provide the training configurations for \thename{}, including experience utilization and  internalization.
The training details for both benchmarks are summarized in \cref{tab:training-cfg}.

For experiments on the Senna-2 benchmark~\cite{senna-2}, we initialize the driving policy from a model pretrained via supervised fine-tuning (SFT) on 10,000 hours of driving data.
All methods reported in \cref{tab:ol-comparison} use the same training data and computational budget to ensure fair comparisons, while those in \cref{tab:reward} start from the same pretrained model.
We define the driving score as a combination of ADE and a binary indicator, which is 0 if a collision occurs and 1 otherwise:

{\vspace{-7pt}\footnotesize
\begin{equation}
\mathrm{DS}_{\mathrm{Senna-2}} = \mathrm{max}\{5-\mathrm{ADE}, 0\} \cdot \mathbb{I}(\mathrm{Collision}=0).
\end{equation}
}%
We use a failure-filtering threshold of 4.8 and a minimum re-rollout improvement of 0.03.

For experiments on NAVSIM v2~\cite{navsim,navsimv2}, we finetune the policy on the \texttt{navtrain} split for 20 epochs using standard SFT.
We then apply \thename{} to this SFT-initialized policy using PDMS as DS, with a failure-filtering threshold of 90 and a minimum re-rollout improvement of 0.5.

\subsection{Datasets and Evaluation Protocols}

We evaluate \thename{} on Senna-2~\cite{senna-2}, NAVSIM v2~\cite{navsim,navsimv2}, and HUGSIM~\cite{hugsim} to assess performance in open-loop, pseudo-closed-loop, and closed-loop settings, respectively.

\paragraph{Senna-2 Benchmark}
The Senna-2 benchmark~\cite{senna-2} is based on real-world driving demonstrations with synchronized multi-view videos, odometry, and navigation information.
We adopt its open-loop evaluation protocol and report Average Displacement Error (ADE), Final Displacement Error (FDE), and Collision Rate (CR).
ADE measures the average L2 distance between prediction and expert trajectory points, while FDE measures the L2 distance between their endpoints.
CR measures the proportion of predictions that result in collisions with surrounding objects.

\paragraph{NAVSIM v2 Benchmark}
NAVSIM v2~\cite{navsim,navsimv2} is a pseudo-closed-loop benchmark that adopts a non-reactive simulation protocol to assess the quality of predicted trajectories.
It provides 103,288 training samples (1,192 driving clips) in the \texttt{navtrain} split and 12,146 evaluation samples (136 driving clips) in the \texttt{navtest} split.
% NAVSIM v1~\cite{navsim} employs the predictive driver model score (PDMS), which combines no at-fault collision (NC), drivable area compliance (DAC), ego progress (EP), time-to-collision (TTC), and comfort (C).
It introduces the extended predictive driver model score (EPDMS), which combines no at-fault collision (NC), drivable area compliance (DAC), ego progress (EP), time-to-collision (TTC), driving direction compliance (DDC), traffic light compliance (TLC), lane keeping (LK), history comfort (HC), and extended comfort (EC):

{\vspace{-7pt}\footnotesize
\begin{align}
% \mathrm{PDMS} &= \mathrm{NC}\cdot\mathrm{DAC}
% \cdot\frac{5\mathrm{EP}+5\mathrm{TTC}+2\mathrm{C}}{12},\\
\mathrm{EPDMS} &= \mathrm{NC}\cdot\mathrm{DAC}\cdot
\mathrm{DDC}\cdot\mathrm{TLC} \nonumber\\
&\quad\cdot\frac{5\mathrm{EP}+5\mathrm{TTC}+2\mathrm{LK}+2\mathrm{HC}+2\mathrm{EC}}{16}.
\end{align}
}

\paragraph{HUGSIM Benchmark}
HUGSIM~\cite{hugsim} is a photorealistic closed-loop driving benchmark based on 3D gaussian splatting, comprising 436 scenarios across four difficulty levels.
We evaluate our NAVSIM-trained policy in a zero-shot setting without additional fine-tuning.
We report Route Completion (RC) and HUGSIM driving score (HD-Score), which jointly assess driving progress, safety, and comfort.

\section{Experience Extraction Prompts}
\label{sec:suppl_prompts}
 
We provide prompt templates used for structured frame analysis and clip consolidation.
For structured frame analysis, the coach receives the driving scene, the predicted trajectory, the expert trajectory, and their corresponding motion summaries and evaluation results.
The coach identifies the driving scenario, analyzes the behavior, and formulates a generalizable experience.
The prompt template for structured frame analysis is provided below.

\begin{promptbox}{Prompt A1: Structured Frame Analysis}
\footnotesize

You are an autonomous driving experience coach.
Your task is to extract a concise, transferable driving experience from the current driving scene and trajectory comparison.

\smallskip
\textbf{Coordinate System.}

Vehicle Coordinate System (VCS), with the ego vehicle at the origin at the current timestep:
\begin{itemize}
    \setlength{\itemsep}{0pt}
    \item x-axis: longitudinal, positive forward.
    \item y-axis: lateral, positive left.
    \item Trajectory sampling: 8 points over the next 4 seconds, at 0.5-second intervals ($t=0.5, 1.0, \ldots, 4.0$ s).
\end{itemize}

Don't perform numerical calculations.
The motion summaries and comparisons can be treated as factual information.

\smallskip
\textbf{Driving Scene}

Navigation instruction: \texttt{[NAVIGATION INSTRUCTION]}

Current ego-vehicle speed: \texttt{[SPEED]} m/s

Visual input (6 camera views): \texttt{[IMAGE INPUT]}

\smallskip
\textbf{Inferior Plan (Plan 1)}

\texttt{[PREDICTED TRAJECTORY]}

Motion trends of Plan 1:
\begin{itemize}
    \setlength{\itemsep}{0pt}
    \item Longitudinal trend: \texttt{[LONGITUDINAL TREND]}
    \item Lateral trend: \texttt{[LATERAL TREND]}
    \item Final longitudinal displacement:
    \texttt{[FINAL X]} m
    \item Final lateral displacement:
    \texttt{[FINAL Y]} m
\end{itemize}

Evaluation: \texttt{[PREDICTED EVALUATION]}

\smallskip
\textbf{Superior Plan (Plan 2)}

\texttt{[EXPERT TRAJECTORY]}

Motion trends of Plan 2:
\begin{itemize}
    \setlength{\itemsep}{0pt}
    \item Longitudinal trend: \texttt{[LONGITUDINAL TREND]}
    \item Lateral trend: \texttt{[LATERAL TREND]}
    \item Final longitudinal displacement:
    \texttt{[FINAL X]} m
    \item Final lateral displacement:
    \texttt{[FINAL Y]} m
\end{itemize}

Evaluation: \texttt{[PLAN 2 EVALUATION]}

\smallskip
\textbf{Trajectory Comparison}

Automatically computed comparison between Plan 1
and Plan 2:

\texttt{[TRAJECTORY COMPARISON]}

\smallskip
\textbf{Task}

Analyze why Plan 2 performs better in the current driving scene. Focus on the following questions:

\begin{enumerate}
    \setlength{\itemsep}{0pt}
    \item What is the current driving scenario?
    \item Which behavior of Plan 1 is suboptimal?
    \item What driving behavior should be preferred?
    \item What general driving experience can be transferred to similar future scenarios?
\end{enumerate}

\smallskip
\textbf{Constraints}
\begin{itemize}
    \setlength{\itemsep}{0pt}
    \item Do not repeat numerical evaluation metrics.
    \item Do not provide only scene-specific corrective instructions.
    \item The final experience should be concise, causally clear, and reusable in similar scenarios, following the format:
    [When ..., the driver should/should not ...].
\end{itemize}

\smallskip
\textbf{Output Format}

\textbf{Scene:} [Brief description of the driving scene]

\textbf{Problem:} [Main problem with Plan 1]

\textbf{Preferred Behavior:} [Preferred driving behavior]

\textbf{Experience:} [One concise, transferable driving principle]

\end{promptbox}

The clip consolidation prompt template is shown below.

\begin{promptbox}{Prompt A2: Clip Consolidation}
\footnotesize

You are an autonomous driving experience consolidation expert.

You will receive multiple raw driving experiences extracted from the same driving clip. 
Each raw experience contains four components:

\begin{enumerate}
    \setlength{\itemsep}{0pt}
    \item \textbf{Scene:} The driving scenario associated with the experience.
    \item \textbf{Problem:} The main issue in the planned trajectory.
    \item \textbf{Preferred Behavior:} The preferred driving behavior.
    \item \textbf{Experience:} A concise, transferable driving principle.
\end{enumerate}

Your task is to consolidate these raw experiences into a compact set of consistent, non-redundant, and transferable driving experiences.

\smallskip
\textbf{Important Principles}

\begin{itemize}
    \setlength{\itemsep}{0pt}
    \setlength{\topsep}{2pt}
    \item Multiple raw experiences may describe the same underlying driving experience. The criteria for merging are whether experiences address the same problem and recommend compatible behaviors.
    \item Complementary experiences should remain independent. Keep experiences addressing different problems separate, even if they occur in the same scene.
    \item Some experiences may be contradictory. If a conflict cannot be resolved from the provided information, discard the conflicting group rather than arbitrarily selecting one interpretation.
    \item Do not invent scene facts, objects, risks, or driving constraints absent from the raw experiences. Avoid specific coordinates, timestamps, or trajectory-point editing instructions.
    \item The final experiences should describe transferable driving principles rather than clip-specific corrections.
    \item Prefer concise causal rules in the form:
    [When ..., the driver should/should not ... because ...].
\end{itemize}

\smallskip
\textbf{Raw Experiences}

\texttt{[RAW EXPERIENCES]}

\smallskip
\textbf{Consolidation Procedure}

\begin{enumerate}
    \setlength{\itemsep}{0pt}
    \setlength{\topsep}{2pt}
    \item Identify experiences that address the same underlying driving scenario and problem.
    \item Group semantically equivalent experiences.
    \item Within each group, classify the recommended behaviors into three categories:
    \begin{itemize}
        \setlength{\itemsep}{0pt}
        \item \textbf{Consistent:} Identical or compatible behaviors.
        \item \textbf{Conditional:} Apparently different behaviors that are valid under distinct conditions.
        \item \textbf{Conflicting:} Incompatible behaviors for the same problem without sufficient information to explain the differences.
    \end{itemize}
    \item Merge consistent experiences into a single canonical experience.
    \item Keep experiences addressing different problems as separate canonical experiences.
    \item For conditional cases, explicitly preserve the conditions if they are present in the raw experiences.
    \item Discard unresolved conflicting groups.
    \item Remove redundant expressions and overly scene-specific details.
    \item Output at most three canonical experiences.
\end{enumerate}

\smallskip
\textbf{Output Format}

Output JSON containing two arrays:
\texttt{canonical\_experiences} and
\texttt{discarded\_groups}.
Use keys exactly as specified.
Do not include markdown code fences or additional explanations.

\smallskip
\texttt{\{}
\par\hspace{1em}\texttt{"canonical\_experiences": [}
\par\hspace{2em}\texttt{\{}
\par\hspace{3em}\texttt{"scene": "<Scene description>",}
\par\hspace{3em}\texttt{"problem": "<Core planning problem>",}
\par\hspace{3em}\texttt{"preferred\_behavior": "<Preferred behavior>",}
\par\hspace{3em}\texttt{"experience": "<Experience>",}
\par\hspace{3em}\texttt{"support": [1, 3, 4]}
\par\hspace{2em}\texttt{\}}
\par\hspace{1em}\texttt{],}
\par\hspace{1em}\texttt{"discarded\_groups": [}
\par\hspace{2em}\texttt{\{}
\par\hspace{3em}\texttt{"raw\_indices": [2, 5],}
\par\hspace{3em}\texttt{"reason": "<Discard reason>",}
\par\hspace{3em}\texttt{"explanation": "<Brief explanation>"}
\par\hspace{2em}\texttt{\}}
\par\hspace{1em}\texttt{]}
\par\texttt{\}}

\smallskip
\textbf{Rules}

\begin{itemize}
    \setlength{\itemsep}{0pt}
    \setlength{\topsep}{2pt}
    \item The \texttt{canonical\_experiences} array must contain at most three experiences.
    \item If all raw experiences are redundant, output one canonical experience and an empty
    \texttt{discarded\_groups} array.
    \item If all candidate groups are conflicting or too ambiguous, output an empty
    \texttt{canonical\_experiences} array and list the reasons in \texttt{discarded\_groups}.
    \item The indices in \texttt{support} and
    \texttt{raw\_indices} refer to the original experience indices, numbered from 1 to N.
    \item Discard reasons include redundancy, conflict, ambiguity, and lack of transferability.
    \item The output must be valid JSON for direct programmatic parsing.
\end{itemize}

\end{promptbox}

\begin{table}[h]
    \centering
    \tablestyle{1.8pt}{1.0}
    \caption{\textbf{Ablation study on prompt components.} We evaluate the effect of removing individual components from the experience extraction prompt.}
    \label{tab:prompt_ablation}
    \begin{tabular}{lccc}
        \toprule
        Configuration            & FDE (m) $\downarrow$ & ADE (m) $\downarrow$ & CR (\%) $\downarrow$ \\
        \midrule
        \rowcolor{gray!6}
        \multicolumn{4}{c}{\emph{Input Components}}                                                   \\
        w/o video input          & 0.594                & 0.220                & 0.327                \\
        w/o reference trajectory & 0.596                & 0.221                & 0.316                \\
        w/o constraints          & 0.593                & 0.219                & 0.323                \\
        \rowcolor{gray!6}
        \multicolumn{4}{c}{\emph{Output Requirements}}                                                \\
        w/o scene description    & 0.599                & 0.221                & 0.330                \\
        w/o problem analysis     & 0.592                & 0.219                & 0.330                \\
        w/o preferred behavior   & 0.599                & 0.222                & 0.315                \\
        \midrule
        \rowcolor{gray!12}
        \textbf{Full Prompt}     & \textbf{0.585}       & \textbf{0.218}       & \textbf{0.310}       \\
        \bottomrule
    \end{tabular}
\end{table}

\section{Additional Ablation Studies}
\label{sec:suppl_ablation}

This section presents additional ablation studies to examine the effects of key design choices in \thename{}, including the components of the structured experience extraction, the training hyperparameters of experience internalization, and the scale of the coach model.

\begin{figure*}[t]
    \centering
    \vspace{-3pt}
    \captionsetup[subfigure]{justification=centering}
    \begin{subfigure}[t]{0.31\textwidth}
        \centering
        \includegraphics[width=\linewidth]{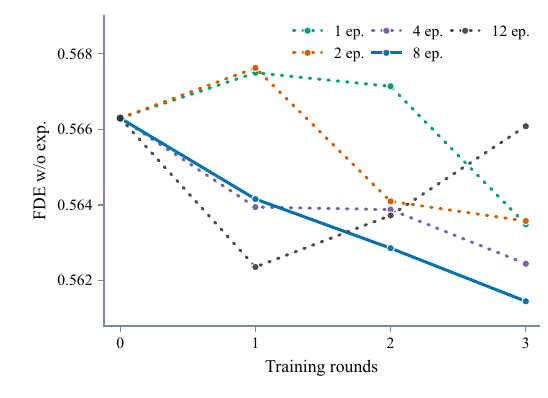}
        \caption{Training epochs.}
        \label{fig:phase2-epochs}
    \end{subfigure}
    \hfill
    \begin{subfigure}[t]{0.31\textwidth}
        \centering
        \includegraphics[width=\linewidth]{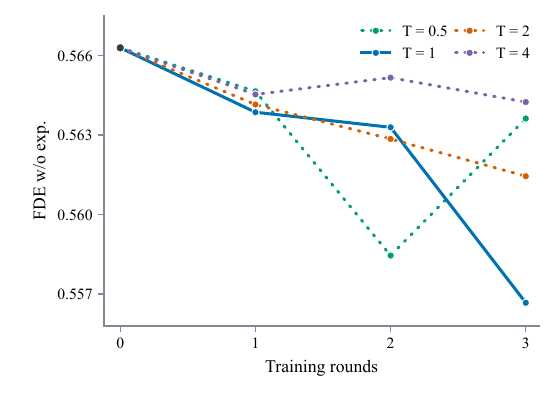}
        \caption{Distillation temperature.}
        \label{fig:phase2-temperature}
    \end{subfigure}
    \hfill
    \begin{subfigure}[t]{0.31\textwidth}
        \centering
        \includegraphics[width=\linewidth]{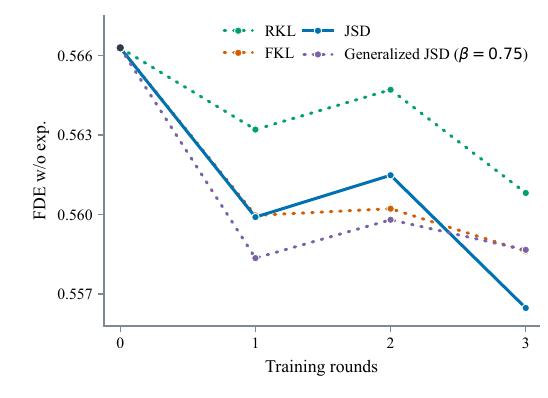}
        \caption{Divergence objective.}
        \label{fig:phase2-divergence}
    \end{subfigure}
    \caption{\textbf{Ablation studies on EI training hyperparameters.}}
    \label{fig:phase2-ablation}
    \vspace{-7pt}
\end{figure*}

\begin{table}[t]
    \tablestyle{10pt}{1.0}
    \caption{\textbf{Effect of coach model size in Stage 1.} We report FDE, ADE, and CR for different coach model sizes. All configurations start from the same SFT-initialized driving policy.}
    \label{tab:coach_size_stg1}
    \begin{tabular}{lccc}
        \toprule
        Method & FDE (m) $\downarrow$ & ADE (m) $\downarrow$ & CR(\%) $\downarrow$ \\
        \midrule
        4B     & 0.576                & 0.213                & 0.308               \\
        9B     & 0.566                & \textbf{0.209}       & 0.314               \\
        27B    & \textbf{0.563}       & \textbf{0.209}       & \textbf{0.302}      \\
        \bottomrule
    \end{tabular}
\end{table}

\subsection{Structured Experience Extraction}
We investigate the effects of components in the structured frame analysis prompt, including three input components and three structured output requirements.
Due to computational constraints, we conduct experiments with only 2,000 training steps of Stage 1.
As shown in \cref{tab:prompt_ablation}, removing any component leads to performance degradation, while the full prompt achieves the best results across all metrics.

For the input components, removing the video input or reference trajectory noticeably degrades performance, which indicates the importance of visual scene information and trajectory comparison for effective experience extraction.
For the output requirements, removing the scene description or preferred behavior field leads to larger trajectory prediction errors, while removing the problem analysis field has a greater impact on collision rate.
These results suggest that explicit structured analysis helps the coach extract more effective driving principles.
Although only the final \emph{Experience} field is retained for training, the intermediate analysis fields still contribute to the experience quality.

\subsection{EI Training Hyperparameters}
We investigate the effects of three key hyperparameters in experience internalization (EI), \ie, training epochs, distillation temperature, and divergence objective.
As shown in \cref{fig:phase2-ablation}, we evaluate each configuration over three EI training rounds and report the FDE without experience input.

\paragraph{Training epochs}
For each experience extraction round, we vary the training epochs to observe its impact on the training performance.
As shown in \cref{fig:phase2-epochs}, training for 8 epochs per round consistently reduces FDE across successive rounds and achieves the best final performance.
Fewer epochs provide insufficient optimization, while longer training does not yield consistent improvements.

\paragraph{Distillation temperature}
We vary the distillation temperature to study its effect on the EI training performance.
As shown in \cref{fig:phase2-temperature}, a moderate temperature of 1 achieves the best balance between learning from the coach and maintaining stability in training.
Extremely low or high temperatures lead to suboptimal performance.

\paragraph{Divergence objective}
As shown in \cref{fig:phase2-divergence}, we compare reverse KL (RKL), forward KL (FKL), Jensen-Shannon divergence (JSD), and generalized JSD ($\beta=0.75$).
JSD achieves the best final performance, while surprisingly, RKL consistently underperforms the other objectives despite its common usage in OP(S)D.
These observations highlight the importance of selecting an appropriate objective to ensure effective experience internalization.

\subsection{Coach Model Size}
We investigate the effect of coach model scale on the two stages of \thename{} using Qwen3.5 models~\cite{qwen3.5} with 4B, 9B, and 27B parameters.
As illustrated in \cref{tab:coach_size_stg1}, larger coach models generally yield better performance in the first stage, with the 27B model achieving the lowest FDE, ADE, and CR.
This suggests that stronger coaches provide higher-quality experiences that help establish the policy's experience utilization capability.
In Stage 2, all configurations are initialized from the same policy trained with the 9B coach in Stage 1.
The performance differences across coach sizes become substantially smaller, as shown in \cref{tab:coach_size_stg2}.
These results suggest that coach model size has a greater impact on establishing experience utilization capability than on subsequent experience internalization.
Considering the trade-off between performance and computational cost, we adopt the 9B coach throughout our experiments.

\begin{table}[t]
    \tablestyle{10pt}{1.0}
    \caption{\textbf{Effect of coach model size in Stage 2.} We report FDE, ADE, and CR for different coach model sizes. All configurations start from the policy obtained after Stage 1 with the 9B coach.}
    \label{tab:coach_size_stg2}
    \begin{tabular}{lccc}
        \toprule
        Method & FDE (m) $\downarrow$ & ADE (m) $\downarrow$ & CR(\%) $\downarrow$ \\
        \midrule
        4B     & 0.554                & \textbf{0.205}       & 0.288               \\
        9B     & \textbf{0.553}       & \textbf{0.205}       & \textbf{0.279}      \\
        27B    & 0.554                & 0.206                & 0.283               \\
        \bottomrule
    \end{tabular}
\end{table}

\section{Discussions on Experience Learning}
\label{sec:suppl_discussion}

In this section, we provide further discussions on \thename{}, with a focus on the generalization across driving scenarios and the quality of the extracted experiences.

\begin{table}[t]
    \tablestyle{5.6pt}{1.0}
    \caption{\textbf{Generalization of experience utilization.} We report the performance of the Stage 1 policy with no experience, matched experience, and randomly shuffled experience from other clips.}
    \label{tab:generalize_stg1}
    \begin{tabular}{lccc}
        \toprule
        Method           & FDE (m) $\downarrow$ & ADE (m) $\downarrow$ & CR(\%) $\downarrow$ \\
        \midrule
        W/o exp.         & 0.566                & 0.209                & 0.314               \\
        W/ matched exp.  & 0.557                & 0.207                & 0.310               \\
        W/ shuffled exp. & 0.559                & 0.208                & 0.292               \\
        \bottomrule
    \end{tabular}
\end{table}

\begin{table}[t]
    \tablestyle{5.8pt}{1.0}
    \caption{\textbf{Effect of experience matching on internalization.} We compare standard EI with EI trained using shuffled experiences from other driving clips. Both settings start from the same Stage 1 policy and are evaluated without experience input.}
    \label{tab:generalize_stg2}
    \begin{tabular}{lccc}
        \toprule
        Method           & FDE (m) $\downarrow$ & ADE (m) $\downarrow$ & CR(\%) $\downarrow$ \\
        \midrule
        Standard         & 0.552                & 0.205                & 0.279               \\
        W/ shuffled exp. & 0.553                & 0.205                & 0.290               \\
        \bottomrule
    \end{tabular}
\end{table}

\subsection{Generalization of Driving Experiences}

\paragraph{Cross-Scenario Experience Utilization}
To investigate whether the extracted experiences can generalize across driving scenarios, we evaluate the policy after Stage 1 under three settings, \ie, with no experience, matched experience, and shuffled experience randomly assigned from other driving clips.
As shown in \cref{tab:generalize_stg1}, both matched and shuffled experiences improve trajectory prediction accuracy over the experience-free baseline.
Notably, shuffled experiences achieve performance comparable to matched experiences and yield a lower collision rate.
These results suggest that the extracted driving principles can provide useful guidance across different scenarios without requiring an exact match to their original contexts.

\paragraph{Generalization in Experience Internalization}
We further investigate whether experiences from different scenarios can support experience internalization.
Starting from the same Stage 1 policy, we compare standard EI with a variant trained using experiences randomly shuffled across driving clips.
Both models are evaluated without experience input.
As shown in \cref{tab:generalize_stg2}, the two settings achieve nearly identical FDE and ADE, with only a slight increase in collision rate for shuffled experiences.
These results suggest that cross-scene experiences can provide effective supervision for internalization, even without strict scene matching.

\subsection{Experience Quality}
\paragraph{Proportion of Beneficial Experiences}
We compare driving scores with and without experience input during re-rollout validation.
As shown in \cref{tab:experience_quality}, the proportion of clips that benefit from experience rises from 28.7\% to 32.6\% after Stage~1, while the on-par proportion falls from 47.8\% to 41.1\%.
Although negative outcomes also become more frequent, the mean score loss in those cases decreases from 0.097 to 0.062.
These results suggest that Stage~1 improves experience utilization.
The policy benefits from guidance more often and incurs a smaller average loss when guidance degrades planning.
Even after Stage~1, however, only about one in three clips shows a clear benefit, which underscores the importance of re-rollout validation for selecting experiences for training.

\begin{table}[t]
    \centering
    \tablestyle{6pt}{1.0}
    \caption{\textbf{Analysis of experience effectiveness.} We report the proportions of better, on-par, and worse outcomes, along with the mean change in driving score ($\Delta$DS), before and after Stage 1.}
    \label{tab:experience_quality}
    \begin{tabular}{llccc}
        \toprule
        Policy & Metric & Better & On-par & Worse \\
        \midrule
        \multirow{2}{*}{Initial} & Proportion (\%) & 28.7 & 47.8 & 23.5 \\
        & Mean $\Delta$DS & +0.096 & +0.001 & -0.097 \\
        \midrule
        \multirow{2}{*}{Stage 1} & Proportion (\%) & 32.6 & 41.1 & 26.3 \\
        & Mean $\Delta$DS & +0.085 & 0 & -0.062 \\
        \bottomrule
    \end{tabular}
    \vspace{-3pt}
\end{table}

\paragraph{Failure mode analysis}
We further randomly sample 1,000 cases with degraded planning performance and manually categorize their failures into four types:

\begin{itemize}
    \item \textbf{Experience misapplication:} The policy fails to effectively utilize reasonable driving guidance.
    \item \textbf{Ambiguous guidance:} The experience contains unclear or conflicting behavioral recommendations.
    \item \textbf{Incorrect guidance:} The experience recommends behaviors that contradict the reference trajectory.
    \item \textbf{Overgeneralization:} The experience overlooks distinct driving conditions and produces overly broad guidance.
\end{itemize}

\begin{figure}[t]
    \centering
    \includegraphics[width=0.8\columnwidth]{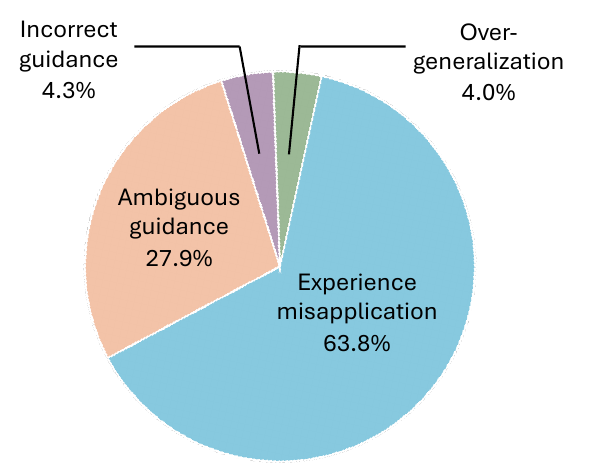}
    \vspace{-3pt}
    \caption{\textbf{Failure mode distribution for degraded cases.}}
    \label{fig:experience-failure-modes}
    \vspace{-3pt}
\end{figure}

As shown in \cref{fig:experience-failure-modes}, experience misapplication and ambiguous guidance dominate.
This suggests that failures primarily stem from ineffective experience utilization and inconsistent guidance rather than incorrect experiences.
The former indicates that reasonable driving principles may fail to translate into effective planning behaviors.
The latter exposes limitations in consolidating experiences under different driving conditions.
These findings motivate joint optimization of the coach and driving policy for more effective experience utilization~\cite{l2c}, as well as improved experience memory consolidation for consistent and reusable guidance.

\begin{figure*}[t]
    \centering
    \begin{subfigure}{0.98\textwidth}
        \centering
        \includegraphics[width=\linewidth]{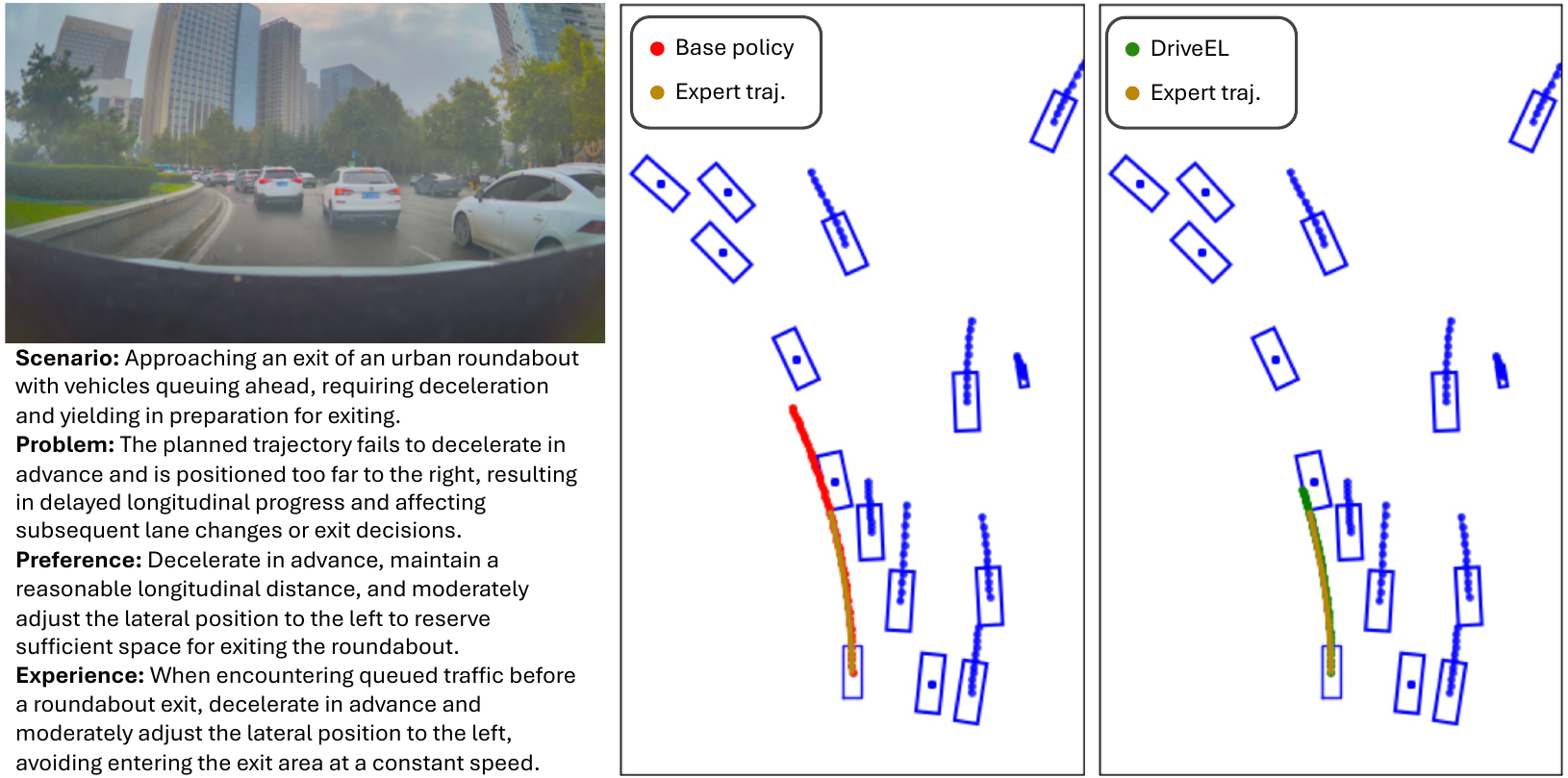}
        \caption{\textbf{Collision avoidance at a roundabout exit.} The base policy overestimates longitudinal progress, while \thename{} predicts a shorter trajectory that reduces the risk of collision with the vehicle ahead.}
        \label{fig:additional-vis1}
    \end{subfigure}
    \par\smallskip
    \begin{subfigure}{0.98\textwidth}
        \centering
        \includegraphics[width=\linewidth]{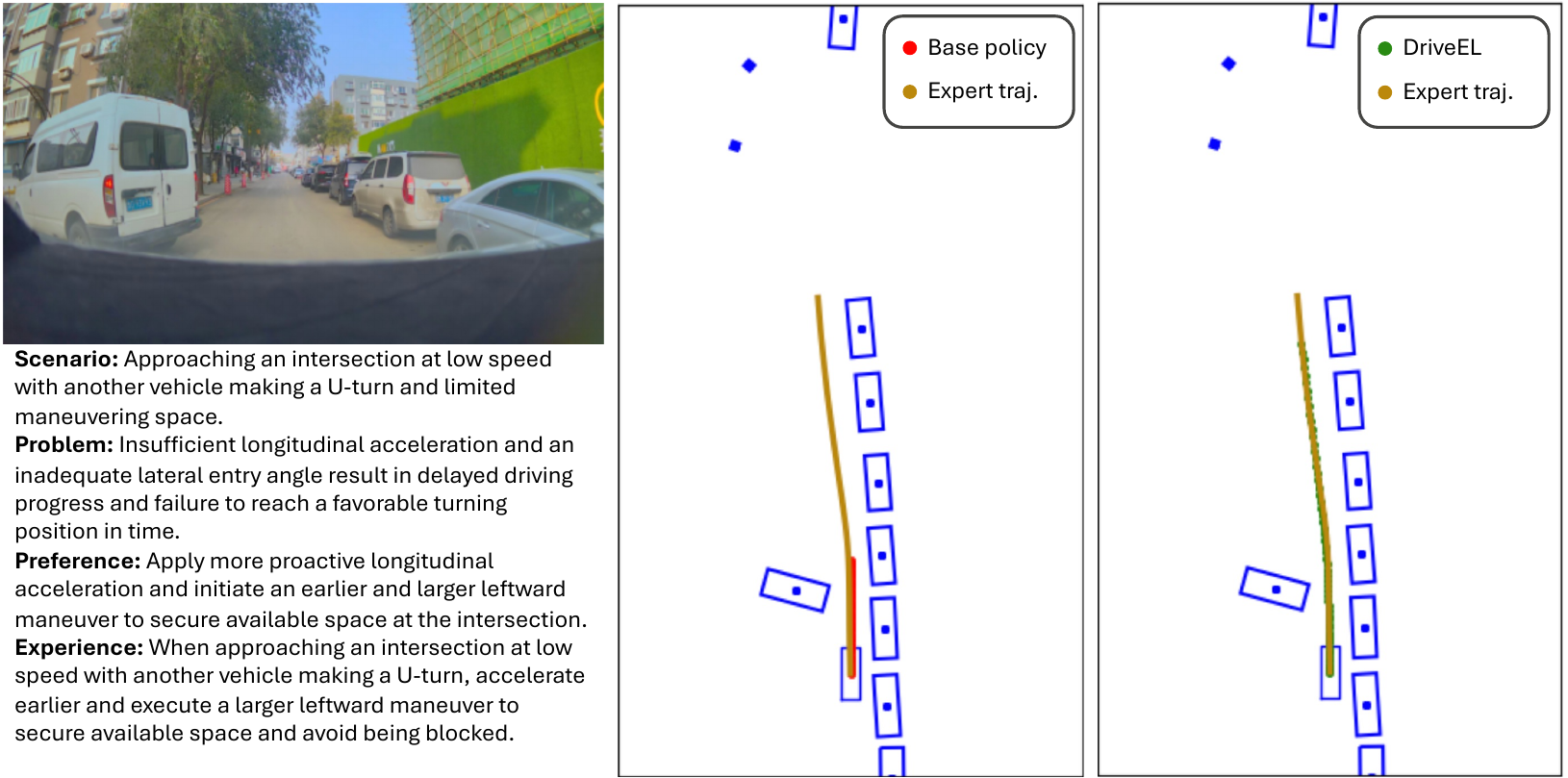}
        \caption{\textbf{Improved ego progress at an intersection.} The base policy underestimates forward progress, while \thename{} plans farther along the expert path and more closely matches the expert's longitudinal displacement.}
        \label{fig:additional-vis2}
    \end{subfigure}
    \vspace{-3pt}
    \caption{\textbf{Qualitative comparison of the base policy and \thename{} on the Senna-2 benchmark~\cite{senna-2}.}}
    \label{fig:additional-vis}
    \vspace{-9.8pt}
\end{figure*}

\section{Additional Qualitative Results}
\label{sec:suppl_qualitative}

We compare the base policy and \thename{} in two Senna-2 scenarios~\cite{senna-2} that call for different longitudinal responses.
At the roundabout exit in \cref{fig:additional-vis1}, the coach recommends early deceleration as traffic queues ahead.
The base policy predicts a trajectory that extends beyond the expert endpoint, while \thename{} predicts a shorter trajectory that leaves more clearance to the vehicle ahead.
On the low-speed approach to the intersection in \cref{fig:additional-vis2}, the base policy makes insufficient forward progress.
The coach recommends earlier acceleration, and \thename{} plans farther along the expert path.
In both scenes, \thename{} adjusts forward progress in line with the extracted guidance.

\end{document}